\documentclass[conference]{IEEEtran}
\IEEEoverridecommandlockouts
\usepackage[utf8]{inputenc}
\usepackage[T1]{fontenc}
\usepackage{graphicx}
\usepackage{amssymb}
\usepackage{amsmath}
\usepackage{amsthm}
\usepackage{enumitem}
\usepackage{booktabs}
\usepackage[hidelinks]{hyperref}
\usepackage{xcolor}
\newcommand{\val}[2]{$#1 \pm #2$}
\newcommand{\valb}[2]{$\boldsymbol{#1 \pm #2}$}

\theoremstyle{definition}

\title{Embedding Metagenomes via\\Parameter-Efficient Fine-Tuning}

\author{
  \IEEEauthorblockN{
    Theo Karaboghossian\textsuperscript{1,2},
    Yann Chevaleyre\textsuperscript{2},
    Kaiyuan Gong\textsuperscript{1,2},
    Jean-Daniel Zucker\textsuperscript{1,3}
  }
  \IEEEauthorblockA{
    \textsuperscript{1}IRD, Sorbonne University, UMMISCO, Bondy, France \\
    \textsuperscript{2}LAMSADE, Universit\'e Paris Dauphine, PSL Research University, Paris, France \\
    \textsuperscript{3}Sorbonne University, INSERM, Nutriomics, Paris, France
  }
}

\begin{document}

\maketitle

\begin{abstract}
Predicting clinical conditions from metagenomes typically relies on heuristic pipelines that reconstruct species-level abundance tables from raw reads against DNA reference databases, discarding signal from organisms absent from those databases and from sub-species and gene-level structure. We propose what is, to our knowledge, the first end-to-end embedding of a whole metagenome, not pooled from per-read embeddings: each metagenome's reads define a masked language modeling task, and the weights of a parameter-efficient fine-tuning (PEFT) of a shared genomic language model serve as a compact, reference-free embedding for standard classifiers. We introduce \textit{prefix delta self-attention}, a deterministic map from the fitted PEFT state to a fixed-size vector, and compare it against representations built from the prefix, the low-rank updates, or their concatenation; a component ablation localizes the downstream signal in the prefix. Across four Pasolli cohorts, an abundance-table random forest attains the higher mean ROC-AUC on three of the four tasks, while on type 2 diabetes our embedding is higher by a small margin that is nonetheless consistent across all ten seeds (Holm-adjusted $p\le0.02$); among the random-forest wins, only cirrhosis clearly exceeds run-to-run variation. On macro-$F_1$, which is more sensitive to the minority class, our embedding attains the higher mean on three of the four tasks. Although it does not yet outperform abundance tables, the method demonstrates that whole metagenomes can be embedded reference-free from their own reads, transposing the weights-as-representation idea to a new data type and opening a direction that reference-based pipelines cannot follow.

\end{abstract}

\begin{IEEEkeywords}
metagenomics, parameter-efficient fine-tuning, genomic language models, representation learning, self-supervised learning
\end{IEEEkeywords}

\section{Introduction}

Recent works have shown that the composition of an individual's gut microbiome (the community of bacteria living in the intestinal tract) plays an important role in overall health. Correlations have been established between microbiome composition and clinical conditions, such as inflammatory bowel disease~\cite{ibdmicro} and type 2 diabetes~\cite{t2dmicro}. This makes the microbiome a natural target for predictive modeling; however, no current sequencing technology returns a microbiome composition directly: what is recovered is instead a {\em metagenome}, a large unordered collection of DNA fragments (called {\em reads}) sampled from the genomes of the bacteria present in the gut. Human gut metagenomic datasets generated with Illumina shotgun sequencing typically contain tens of millions of reads of length 150 to 250 nucleotides each~\cite{shotgunreads}. Current bioinformatics pipelines exploit this information by first recovering a snapshot of an individual's microbiome through heuristics and reference tables, aiming to reconstruct bacterial genomes from the available reads.

We propose to replace this reference-dependent pipeline with an end-to-end deep learning model operating directly on the raw reads, which retain information that reference-based profiling discards by construction---reads from organisms absent from the reference databases, and sub-species and gene-level structure collapsed by taxonomic abundance tables. Whether this retained information translates into recovered predictive signal is a hypothesis we motivate but do not isolate empirically in this work.

Such an end-to-end approach is not as straightforward as it might appear. The natural supervised setup, with metagenomes as inputs and clinical conditions as targets, is infeasible: a metagenome reaches several billion nucleotides, far beyond the context length of current long-range models~\cite{hyenadna}, and the number of labeled samples is far too small to learn directly from inputs of this size. Yet while a metagenome is too large to be an input, it is the right size to be the {\em training set} of a self-supervised task. Masking part of its reads and predicting them, that is, masked language modeling (MLM), defines a well-posed learning problem for which the dataset is exactly one metagenome. When a model is fitted to this task starting from a shared initialization common to all metagenomes, the parameters it converges to differ from that initialization largely by what is specific to the metagenome at hand. This metagenome-specific displacement in parameter space is a fixed-dimensional, reusable summary of the sample, and it is precisely this object that we take as the embedding.

In practice, the naive version of this idea does not work: a full weight vector of a modern language model has on the order of $10^7$ entries, and using such a vector as an embedding is hopeless when the downstream classifier is trained on cohorts of at most a few hundred diagnosed individuals, an extreme dimensionality-to-sample-size regime. We therefore adapt the base model to each metagenome through {\em parameter-efficient fine-tuning} (PEFT)~\cite{delta}, updating only a small set of additional parameters, such as a low-rank LoRA decomposition~\cite{lora} or a continuous prefix~\cite{soft}. We first continue pre-training a base model on generic gut metagenomic data and then apply PEFT independently on each metagenome; the resulting PEFT parameters form an embedding far lower-dimensional than the full weight vector, and, since the generic microbial signal is already absorbed by the base model, encodes primarily what is specific to that metagenome. Treating the weight displacement produced by fine-tuning as a first-class object that can itself be stored, compared, and composed connects our approach to a recent line of work on task vectors and adapter arithmetic~\cite{taskarithmetic, ties, lorahub} and, more directly, to implicit neural representations, where a fitted network stands for a single data point~\cite{siren, functa} ; to our knowledge, we are the first to use such displacements as per-sample representations of metagenomes.

In summary, this work makes the following contributions:
\begin{itemize}
    \item We introduce a method for embedding metagenomes that casts each metagenome
    as a self-supervised masked language modeling task and uses the resulting
    parameter-efficient fine-tuning (PEFT) weights as a fixed-size embedding, bypassing
    the standard abundance-table reconstruction step. The shared initialization is obtained
    by continuously pretraining the DNABERT-2 genomic language model~\cite{dnabert}
    (117M parameters), augmented with metagenome-specific prefixes, on a corpus of gut
    microbial reads.
    \item We propose \emph{prefix delta self-attention}, a deterministic, parameter-free
    readout that maps the fitted PEFT state (a decoded prefix plus low-rank LoRA factors)
    to a single fixed-size vector by running the model's own self-attention over the prefix
    tokens, using the LoRA updates as the query, key, and value maps. It folds in the LoRA
    factors that a prefix-only readout discards, at the same small embedding dimension.
    \item Across four clinical classification tasks from the Pasolli cohorts, we benchmark
    our embedding against abundance-table baselines (a random forest and TabPFN) and,
    through a component ablation over four readouts of the PEFT state (prefix-only,
    LoRA-only, their concatenation, and prefix delta self-attention), localize the downstream
    signal in the prefix; we further probe generalization with a within-cohort cross-stage
    transfer test.
\end{itemize}
\section{Related Work}\label{related}

\subsection{Predictive modeling from microbiome data}\label{related-microbiome}

Predictive modeling from microbiome data is currently dominated by a two-step pipeline: a metagenome is first reduced to a species- or strain-level abundance table through reference-based reconstruction algorithms~\cite{metaphlan2}, and a classifier is then trained on the resulting tabular representation. Pasolli et al.~\cite{pasolli} provide a canonical machine-learning benchmark for this pipeline through the MetAML framework and an accompanying meta-analysis, from which we reuse four disease cohorts in our experiments. A recent review~\cite{dlmetagenreview} gives a broader account of how deep learning has been applied to the individual steps of this pipeline.

Two representative works are DeepMicro~\cite{deepmicro}, which learns a low-dimensional embedding of abundance vectors with several autoencoder variants (shallow, deep, variational, and convolutional), and PopPhy-CNN~\cite{popphycnn}, which instead arranges abundances over the phylogenetic tree and feeds the resulting matrix to a convolutional network. Genomic foundation models such as DNABERT-2~\cite{dnabert} and METAGENE-1~\cite{metagene1} learn representations directly from DNA reads, but operate at the level of individual sequences. To the best of our knowledge, no prior work bypasses the abundance-table step to produce a metagenome-level representation for host-phenotype prediction.

\subsection{Parameter-efficient fine-tuning}\label{related-peft}

PEFT methods reduce the cost of adapting a pre-trained model by updating only a small set of parameters while keeping the rest of the weights frozen. Originally proposed for adapting language models to downstream NLP tasks, they have since become a standard tool for specializing large foundation models in vision and multimodal settings as well. The main families add adapter modules between transformer layers~\cite{adapter}, prepend continuous prefixes at each layer~\cite{soft}, inject low-rank updates into existing weight matrices~\cite{lora}, or rescale internal activations with learned vectors~\cite{ia3}. He et al.~\cite{unifiedpeft} show that these approaches can be cast as instances of a single design space, and a broader survey is given by Ding et al.~\cite{delta}. Our method combines prefix tuning and LoRA, for reasons of interpretability and expressivity detailed in Section~\ref{method}.

\subsection{PEFT weights as first-class objects}\label{related-peftobj}

Recent work treats fitted model parameters as representations in their own
right. Implicit neural representations encode individual signals in network
weights~\cite{siren,nerf,functa}, while task arithmetic and related methods
operate on fine-tuning updates~\cite{taskarithmetic,ties,lorahub}. We adopt
this perspective at the sample level: each fitted PEFT state represents one
metagenome rather than one downstream task.

\section{Method}\label{method}
We denote a metagenome as $M = \{r_1, \ldots, r_n\}$, a collection of $n \gtrsim 10^7$ short DNA reads. 
The embedding pipeline has two self-supervised stages. First, an Embedder is continuously pretrained on gut metagenomic reads under a masked language modeling (MLM) objective. Second,
the shared Embedder is frozen and a parameter-efficient fine-tuning
(PEFT) state is fitted independently to each metagenome under the same
objective. These embeddings $\phi(M)$, together with the associated clinical labels $y$, are used to train a {\bf Classifier} $g$ in the usual supervised manner on $(\phi(M), y)$ pairs from a labeled cohort. The Classifier is the only component that depends on the downstream classification task. Inference on a new metagenome then consists of a fresh PEFT adaptation to obtain $\phi(M)$, followed by a single Classifier forward pass to obtain the predicted label $g(\phi(M))$.

A practical asymmetry is worth noting: continuous pretraining and each per-metagenome PEFT pass are GPU-bound, whereas the two-layer MLP Classifier trains in minutes on CPU. Most of our methodological effort therefore concentrates on the Embedder and embedding side, where each design choice carries a steep computational cost.

\begin{figure*}[t]
  \centering
  \includegraphics[width=\textwidth]{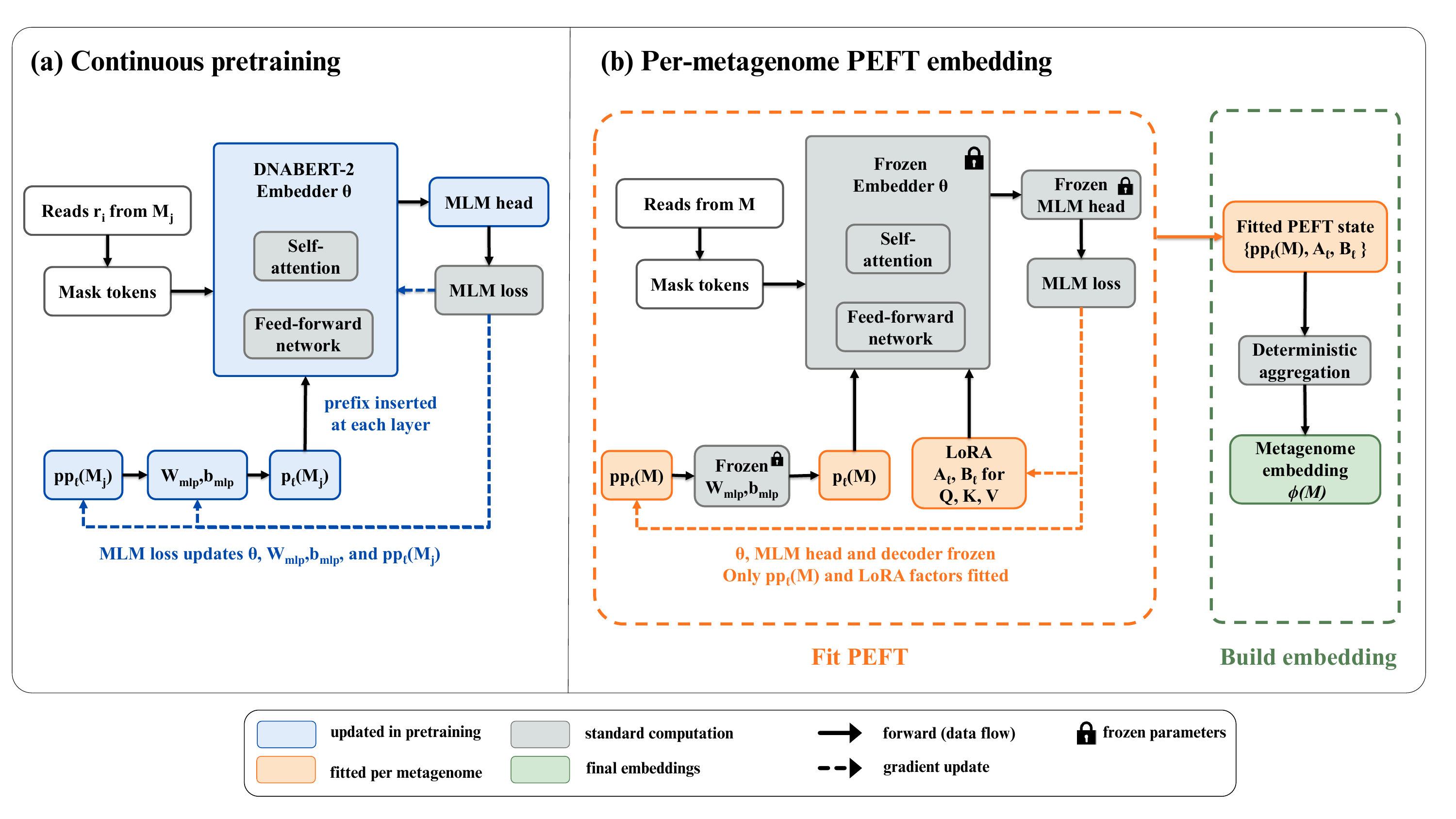}
  \caption{Schematic overview of the two-stage PEFT embedding pipeline. (a) During continuous pretraining, reads from metagenomes are processed by a DNABERT-2-based Embedder augmented with metagenome-specific layer-wise prefixes. The MLM loss updates the shared Embedder parameters, including the MLM head, together with the prefix parameters and prefix decoder. (b) At embedding time, the pretrained Embedder and prefix decoder are frozen. For each metagenome $M$, only a fresh prefix parametrization and LoRA factors on the query, key, and value projections are fitted under the MLM objective. The fitted PEFT state is then converted by \emph{prefix delta self-attention} into the metagenome embedding $\phi(M)$. Here $pp$ denotes the low-dimensional prefix parametrization and $p$ denotes the decoded prefix inserted at each transformer layer.}
  \label{fig:method_overview}
\end{figure*}

Fig.~\ref{fig:method_overview} summarizes the two stages of the proposed pipeline: continuous pretraining of the Embedder with metagenome-specific prefixes, followed by per-metagenome PEFT fitting and deterministic aggregation into an embedding. 

\subsection{Problem Formulation}\label{method-peftembed}

Let $\theta$ denote the frozen Embedder weights and $\omega$ the trainable
per-metagenome PEFT parameters. For a metagenome $M$, let
$\mathcal{L}_{\theta,\omega}(M)$ be the MLM loss obtained by sampling reads
$r\sim M$, masking part of their tokens, and predicting the masked tokens.
The fitted PEFT state is
\[
    \omega^*(M)
    =
    \arg\min_{\omega}\mathcal{L}_{\theta,\omega}(M).
\]
The deterministic readout of Section~\ref{method-readouts} maps
$\omega^*(M)$ to the embedding $\phi(M)$. Since $\theta$ is shared across
metagenomes, $\omega^*(M)$ encodes the sample-dependent adaptation, using
substantially fewer parameters than full-model fine-tuning.


\subsection{Continuous pretraining of the foundation model}\label{method-pretrain}

\paragraph{Architecture}
We use DNABERT-2 (117M parameters)~\cite{dnabert} as the Embedder's base architecture. It builds on an efficient MosaicBERT~\cite{mosaic} implementation, is pretrained on multi-species genomic DNA, and provides both a DNA tokenizer and an initialization that converges faster than training from scratch. We modify it in three ways.
\begin{itemize}
  \item \textbf{Prefix tuning from the start.} As shown in Fig.~\ref{fig:method_overview} a, we incorporate prefix tuning~\cite{soft} from the very beginning of continuous pretraining, prepending a fixed-length learned prefix at each transformer layer. This is necessary because, at embedding time, the prefix is part of the PEFT weight set, and the model must therefore have been trained to use it.
  \item \textbf{FlashAttention disabled.} We disable the Triton-based FlashAttention~\cite{flash} shipped with MosaicBERT: with reads tokenized to roughly $33$ tokens on average, the context window is too short for FlashAttention's gains to outweigh its overhead.
  \item \textbf{ALiBi extended to the prefix.} We retain the ALiBi positional encoding~\cite{alibi} and extend it to the prefix. ALiBi penalizes each attention score in proportion to the distance between the two tokens involved; we give each prefix token a fixed bias to the read tokens that is independent of the read token's position but depends on the prefix token's index. This index dependence is deliberate: a bias shared across all prefix tokens would make them interchangeable and collapse them to a single effective prefix, whereas distinct per-index biases keep them distinguishable. The prefix positions are dropped from the output of each attention layer, so the hidden-state length is preserved from one layer to the next and the relative bias among prefix tokens does not propagate.
\end{itemize}

\paragraph{Continuous pretraining corpus and contamination control}
The continuous pretraining corpus contains $2{,}195$ metagenomes: $1{,}495$
from MetaCardis~\cite{metacardis} and $700$ from the four Pasolli cohorts
used in our downstream evaluation. MetaCardis is not included in the
classification experiments and therefore creates no sample overlap with the
downstream evaluation. Within each Pasolli cohort, $75\%$ of the metagenomes
contribute their first $50{,}000$ reads for continuous pretraining and the
next $10{,}000$ for validation, while the remaining $25\%$ are held out from
continuous pretraining as a control group.
At embedding time, the per-metagenome PEFT loss is computed only on reads beyond the first $1\%$ of each metagenome, thereby excluding the $60{,}000$ reads that may have been seen during continuous pretraining. Since each metagenome contains on the order of $10^7$ reads, this first $1\%$ exceeds $10^5$ reads, more than the $60{,}000$ used for continuous pretraining, so no continuous pretraining read is ever reused at embedding time. This rules out leakage at the level of individual reads. A weaker form of exposure remains, however. Because $75\%$ of each cohort contributes to continuous pretraining, the shared Embedder $\theta$ has seen other reads from most of the metagenomes it later embeds. This exposure is label-free: continuous pretraining is self-supervised and never uses the clinical labels, so it cannot leak the classification target. It could, however, still bias the Embedder toward the read distribution of those samples.

\begin{figure}[htbp]
 \centering
 \includegraphics[width=\linewidth]{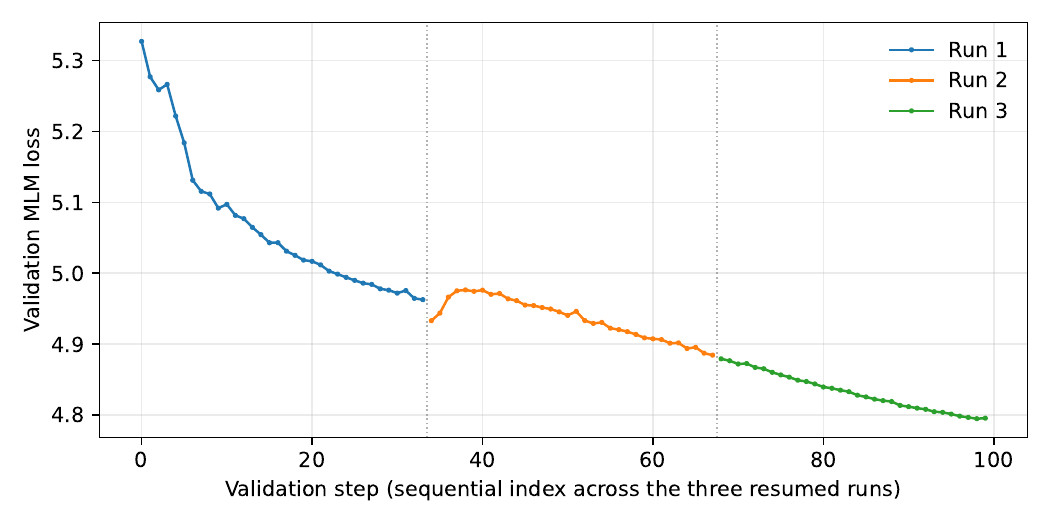}
 \caption{Validation MLM loss during the Embedder continuous pretraining run. Training was split into three successive Slurm jobs (Run 1, Run 2, Run 3) because of the $20$-hour wall-clock cap, each resuming from the checkpoint of the previous. Vertical dotted lines mark the resume points.}
  \label{fig:training_loss}
\end{figure}

\paragraph{Training algorithm}
We train the shared parameters $\theta$ on mixed batches of reads drawn from many metagenomes, each read carrying its own metagenome's prefix, and update each prefix only on the reads of its own metagenome; this per-metagenome online update adapts the scheme of Rei~\cite{rei}. The prefix therefore acts as a per-metagenome signature, which justifies the ALiBi choice above: each prefix is a fixed object inserted into every read of a metagenome, with no meaningful sequence position, so its bias to the read tokens is independent of the read token's position, while remaining index-dependent so the prefix tokens stay distinguishable. Under this schedule, the validation MLM loss decreases throughout this continuous pretraining, with no visible discontinuity where each Slurm job resumes from the previous checkpoint (Figure~\ref{fig:training_loss}).
 
\subsection{Per-metagenome PEFT fitting}\label{method-fitting}
At embedding time, the Embedder's base weights $\theta$ are frozen, and for each metagenome we run PEFT under the MLM objective to obtain its embedding. Two PEFT mechanisms are combined: the prefix tuning already added to the Embedder during continuous pretraining (Section~\ref{method-pretrain}), and LoRA~\cite{lora} updates applied to the query, key, and value projections of each self-attention layer. Combining the two is intended to provide more expressive capacity than either mechanism alone while keeping the number of trainable parameters small. This stage is summarized in Fig.~\ref{fig:method_overview} b.

A Classifier $g$ then takes $\phi(M)$ as input and outputs a label distribution. Given the small size of the classification cohorts (Section~\ref{experiments}), we keep $g$ deliberately simple: a two-layer MLP. It is trained independently for each downstream task with the standard cross-entropy loss.

\paragraph{Implementation details}
The Embedder is DNABERT-2-117M with $L=12$ transformer layers and hidden size $H=768$, augmented with a length-$S=8$ prefix at every layer. Each prefix is parametrized in dimension $500$ and decoded to hidden space by a shared linear layer, initialized from the base model's word-embedding vectors. Continuous pretraining uses AdamW (learning rate $3\times10^{-4}$, weight decay $0.01$, linear warmup ratio $0.05$) with bf16 mixed precision, data-parallel over $8$ A100 GPUs at an effective batch of $16{,}384$ reads. Per-metagenome PEFT fits the length-$8$ prefix together with rank-$8$ LoRA factors on the query, key, and value projections of every layer, using AdamW (weight decay $0.01$) with separate learning rates for the prefix ($10^{-2}$) and the LoRA factors ($3\times10^{-3}$) for $3$ epochs, while the prefix decoder stays frozen at its pretrained value. All downstream classifier experiments use seeds $0$ through $9$.

\subsection{PEFT-State Representations}\label{method-readouts}

The fitted PEFT state has two kinds of metagenome-specific parameters: a decoded prefix at each transformer layer, and low-rank LoRA updates $\Delta W = BA$ to the query, key, and value projections. We obtain the embedding $\phi(M)$ from this state through the model's own machinery: for each layer we apply a single self-attention over the prefix tokens whose query, key, and value maps are the fitted LoRA updates $\Delta W$, and concatenate the per-layer outputs. We call this \emph{prefix delta self-attention}. Concretely, for layer $\ell$,
\[
\tilde{Q}_\ell = p_\ell\,\Delta W^{q}_\ell,\quad
\tilde{K}_\ell = p_\ell\,\Delta W^{k}_\ell,\quad
\tilde{V}_\ell = p_\ell\,\Delta W^{v}_\ell,
\]
\[
\phi(M) = \big[\,h_0;\ h_1;\ \dots;\ h_{L-1}\,\big],
\qquad
h_\ell = \mathrm{Attn}(\tilde{Q}_\ell,\tilde{K}_\ell,\tilde{V}_\ell),
\]
where $p_\ell$ is the decoded prefix and $\Delta W^{\bullet}_\ell = B^{\bullet}_\ell A^{\bullet}_\ell$ is the layer-$\ell$ LoRA update. This yields a fixed-shape, parameter-free vector that summarizes the adaptation through the transformer's own attention structure, using the low-rank updates $\Delta W$ as the query, key, and value maps, rather than an unstructured parameter dump. Because the frozen base weights are excluded, it reuses this attention structure rather than reproducing the adapted model's forward pass. Each metagenome is adapted with about $490{,}000$ PEFT parameters (a $48{,}000$-parameter prefix parametrization and $442{,}368$ LoRA parameters), and $\phi(M)$ has dimension $96\times768 = 73{,}728$.

To identify which parts of the state carry the downstream signal, we compare $\phi(M)$ against three simpler representations of the same checkpoint: the flattened decoded prefix alone (prefix-only), the flattened raw LoRA factors alone (LoRA-only), and their raw concatenation. All four are deterministic, label-free functions of a single fitted checkpoint, computed once and reused across tasks; only the downstream classifier and its hyperparameters are fitted within cross-validation, without access to held-out folds. Their dimensions are listed with the ablation results in Table~\ref{tab:ablation}.

\section{Experiments}\label{experiments}

\subsection{Datasets}\label{exp-datasets}

We use four disease cohorts compiled by Pasolli et al.~\cite{pasolli}, each providing one binary disease-vs-control classification task: cirrhosis, inflammatory bowel disease, obesity, and type 2 diabetes. The cirrhosis cohort contains the original discovery and validation acquisition subsets, which we pool into a single binary cirrhosis-vs-control task.

\begin{table}[t]
  \centering
  \caption{Pasolli cohort sizes and class distributions. Two metagenomes with missing are excluded: HD-49 from cirrhosis and T2D-108 from T2D.}
  \begin{tabular}{l r r}
    \toprule
    Task & $n$ & Ctrl/Case \\
    \midrule
    Cirrhosis & 231 & 113/118 \\
    IBD       & 110 & 85/25 \\
    Obesity   & 253 & 89/164 \\
    T2D       & 344 & 174/170 \\
    \bottomrule
    
  \end{tabular}
  \label{tab:datasets}
\end{table}

Across these four cohorts, each task involves at most a few hundred labeled metagenomes. This motivates the small two-layer MLP Classifier (Section~\ref{method-readouts}).

\subsection{Evaluation Protocol}\label{exp-protocol}

In the absence of a directly comparable end-to-end baseline (Section~\ref{related-microbiome}), we compare our prefix delta self-attention embedding $\phi(M)$ with a two-layer MLP against a random forest trained on species-level abundance tables, which is the standard machine-learning baseline for this family of tasks~\cite{pasolli, deepmicro}. Both methods are evaluated under an identical cross-validation protocol: a stratified $10$-fold outer split for performance estimation, with a stratified inner $3$-fold cross-validation on each outer training fold for hyperparameter selection. The model with the selected hyperparameters is refit on the full outer training fold before evaluation on the outer test fold. Class imbalance is handled by class weights in both models. As a second abundance-table baseline we additionally evaluate TabPFN~\cite{tabpfn}, a tabular foundation model that produces predictions on small tables without task-specific training; it is applied to the same species-level abundance tables under the same outer $10$-fold splits, with $8$ ensemble estimators and otherwise default settings, and with neither inner hyperparameter search nor class weighting.

For the MLP, the inner search is an exhaustive grid over hidden dimensions $\{(256, 128), (128, 64)\}$, learning rates $\{10^{-3}, 3 \cdot 10^{-4}, 10^{-4}\}$, and dropout parameters $\{0.2, 0.4\}$, with batch size fixed to $32$, for a total of $12$ combinations. For the random forest, the inner search is a $50$-sample random search over the number of trees, maximum depth, minimum samples per split and leaf, the feature-subsampling rule, and bootstrapping. The inner score is one-vs-rest ROC-AUC for both models. We report macro-$F_1$ and one-vs-rest ROC-AUC, aggregated in two stages: within each of ten random seeds we average over the ten outer folds, and we then report the mean and standard deviation of these per-seed scores across the ten seeds. For each task and metric we further compare our pipeline against each baseline with a two-sided Wilcoxon signed-rank test~\cite{wilcoxon} over the ten per-seed scores, applying a Holm--Bonferroni correction~\cite{holm} across the eight task--metric comparisons. Because the ten seeds reshuffle the cross-validation folds over the same fixed set of metagenomes, this assesses whether a gap is stable to cross-validation randomness rather than significant at the population level.

\subsection{Representation Comparison}\label{exp-ablation}

To study which parts of the fitted PEFT state carry the downstream signal, we compare the four representations of Section~\ref{method-readouts} (prefix delta self-attention, prefix-only, LoRA-only, and their raw concatenation) under a common protocol. Each representation is evaluated with four classifiers ($L_2$- and $L_1$-regularized logistic regression, an Elastic-Net classifier trained by stochastic gradient descent, and a two-layer MLP) on the four datasets using outer-10 nested cross-validation, giving 16 matched dataset-classifier blocks per representation. Macro-$F_1$ is the primary ranking metric, with ROC-AUC and balanced accuracy as secondary diagnostics. For cirrhosis, pooled cross-validation enters this comparison; we additionally report directional cross-stage transfer (training the downstream classifier on one acquisition stage and evaluating it on the other) as a separate, within-cohort probe of generalization (Table~\ref{tab:transfer}). Because the embeddings are computed once and held fixed, the ten seeds vary only the cross-validation fold assignment and the classifier training (initialization and stochastic optimization); repeating over them assesses whether a gap is stable to this downstream randomness rather than significant at the population level. Single-seed numbers are treated as screening only.

\section{Results}\label{results}

\subsection{Abundance-Table Benchmark}\label{results-benchmark}

Table~\ref{tab:results} compares the abundance-table baselines with our prefix delta
self-attention embedding~($\phi$) read out by a two-layer MLP.

Measured by ROC-AUC, the random forest is higher on three of the four tasks---cirrhosis ($0.934$ vs.\ $0.869$), IBD ($0.887$ vs.\ $0.860$), and obesity ($0.639$ vs.\ $0.592$)---while on T2D our pipeline is slightly higher ($0.756$ vs.\ $0.734$). Judged against the standard deviation of the per-seed paired differences over ten seeds, only the cirrhosis gap ($0.065 \pm 0.013$) clearly exceeds run-to-run variation; the IBD gap ($0.027 \pm 0.041$) is smaller than that variation, the obesity gap ($0.047 \pm 0.045$) is comparable to it, and on T2D the $0.022 \pm 0.013$ difference favors our pipeline. This T2D advantage in ROC-AUC is consistent across all ten seeds (Holm-adjusted signed-rank $p\le0.02$).

On macro-$F_1$, the ordering differs from ROC-AUC: our pipeline attains the higher mean on IBD ($0.714$ vs.\ $0.562$), obesity ($0.538$ vs.\ $0.495$), and T2D ($0.688$ vs.\ $0.656$), with the random forest higher only on cirrhosis ($0.774$ vs.\ $0.859$). The largest margin, on IBD, coincides with the most class-imbalanced task ($85/25$). A paired signed-rank test over the ten seeds confirms this ordering: our pipeline's macro-$F_1$ is reliably higher on IBD, obesity, and T2D (higher on $9$--$10$ of the ten seeds, adjusted $p\le0.02$) and reliably lower on cirrhosis (adjusted $p\le0.02$). These tests measure stability across cross-validation re-runs, not population-level significance.

TabPFN, a tabular foundation model, is a comparably strong abundance-table baseline: its ROC-AUC stays within $0.015$ of the random forest on every task, and our pipeline stands in the same relation to it as to the random forest (higher on T2D, lower on the other three).

\begin{table*}[t]
  \centering
  \footnotesize
  \setlength{\tabcolsep}{4pt}
  \renewcommand{\arraystretch}{1.0}
  \caption{Abundance-table baselines vs.\ our $\phi$+MLP pipeline on four Pasolli tasks (mean\,$\pm$\,SD over ten seeds; AUC is one-vs-rest ROC-AUC). RF and our MLP use class weighting; TabPFN uses $8$ ensemble estimators and otherwise default settings. Bold marks where our pipeline is reliably higher than RF (Holm-corrected signed-rank, $p<0.05$); only IBD AUC is not significant.}
  \label{tab:results}
  \begin{tabular}{l cc cc cc}
    \toprule
    & \multicolumn{2}{c}{RF on abundances}
    & \multicolumn{2}{c}{TabPFN on abundances} 
    & \multicolumn{2}{c}{$\phi$ + MLP (ours)} \\
    \cmidrule(lr){2-3}\cmidrule(lr){4-5}\cmidrule(lr){6-7}
    Task & macro-$F_1$ & AUC & macro-$F_1$ & AUC & macro-$F_1$ & AUC \\
    \midrule
    Cirrhosis & \val{0.859}{0.013} & \val{0.934}{0.006} & \val{0.864}{0.008} & \val{0.939}{0.004} & \val{0.774}{0.019} & \val{0.869}{0.015} \\
    IBD       & \val{0.562}{0.040} & \val{0.887}{0.025} & \val{0.671}{0.049} & \val{0.898}{0.013} & \valb{0.714}{0.058} & \val{0.860}{0.034} \\
    Obesity   & \val{0.495}{0.019} & \val{0.639}{0.024} & \val{0.429}{0.014} & \val{0.635}{0.013} & \valb{0.538}{0.028} & \val{0.592}{0.033} \\
    T2D       & \val{0.656}{0.012} & \val{0.734}{0.010} & \val{0.671}{0.015} & \val{0.749}{0.010} & \valb{0.688}{0.016} & \valb{0.756}{0.009} \\
    \bottomrule
  \end{tabular}
\end{table*}

\subsection{PEFT-State Representation Ablation}\label{results-readouts}

Table~\ref{tab:ablation} reports macro-$F_1$ and AUC for the four representations of the
fitted PEFT state, each averaged over the 16 dataset--classifier blocks and ten seeds.

\begin{table*}[t]
  \centering
  \footnotesize
  \setlength{\tabcolsep}{4pt}
  \caption{Component ablation of the four PEFT-state representations, averaged over the
  16 dataset--classifier blocks (ten seeds). ``Prefix''/``LoRA'' indicate which component
  the representation uses; ``Agg.'' is how they are combined. Macro-$F_1$ is the primary
  metric.}
  \label{tab:ablation}
  \begin{tabular}{l cc l r cc}
    \toprule
    Representation & Prefix & LoRA & Agg. & Dim & macro-$F_1$ & AUC \\
    \midrule
    Prefix-only              & \checkmark & --         & flatten   & 73{,}728  & \val{0.678}{0.004} & \val{0.753}{0.007} \\
    LoRA-only                & --         & \checkmark & flatten   & 442{,}368 & \val{0.586}{0.008} & \val{0.699}{0.009} \\
    Prefix $+$ LoRA          & \checkmark & \checkmark & concat    & 516{,}096 & \val{0.652}{0.005} & \val{0.753}{0.007} \\
    Prefix delta self-attn.\ & \checkmark & \checkmark & attention & 73{,}728  & \val{0.671}{0.009} & \val{0.752}{0.004} \\
    \bottomrule
  \end{tabular}
\end{table*}

The downstream signal is carried mainly by the prefix: the prefix-only representation and prefix delta self-attention are the two strongest and differ by only $0.007$ macro-$F_1$ (prefix-only marginally higher, within the per-seed variation of both), while LoRA-only trails by $0.092$ and the raw concatenation sits in between. Prefix delta self-attention therefore performs comparably to the prefix-only representation at the \emph{same} dimensionality ($73{,}728$)---without improving on it---while incorporating the LoRA factors through attention rather than concatenation.

\paragraph{Cross-stage transfer}

Because the cirrhosis cohort comprises two acquisition stages (discovery and validation), we train the downstream classifier on each (fixed) representation using the metagenomes of one stage and evaluate it on the other; the representations themselves are precomputed and unchanged. Table~\ref{tab:transfer} reports macro-$F_1$ for both directions.

\begin{table}[!tb]
  \centering
  \footnotesize
  \caption{Cirrhosis cross-stage transfer (macro-$F_1$). For each representation the downstream classifier is trained on one acquisition stage and evaluated on the other; the representations are precomputed and fixed. Scores are averaged over the four classifiers within each seed, then reported as mean\,$\pm$\,SD over ten seeds. D$\to$V trains on discovery and tests on validation; V$\to$D is the reverse.}
  \label{tab:transfer}
  \begin{tabular}{l cc}
    \toprule
    Representation & D$\to$V & V$\to$D \\
    \midrule
    Prefix-only              & \val{0.799}{0.027} & \val{0.673}{0.022} \\
    LoRA-only                & \val{0.706}{0.019} & \val{0.516}{0.033} \\
    Prefix $+$ LoRA          & \val{0.752}{0.036} & \val{0.671}{0.026} \\
    Prefix delta self-attn.  & \val{0.761}{0.024} & \val{0.653}{0.031} \\
    \bottomrule
  \end{tabular}
\end{table}

Transfer is asymmetric, with D$\to$V exceeding V$\to$D by up to $0.189$ macro-$F_1$; the
prefix-containing representations retain the higher reverse-direction (V$\to$D) score
($0.653$--$0.673$), while LoRA-only degrades the most, collapsing to $0.516$. This is
a within-cohort, cross-acquisition-stage probe; full cross-study transfer across independent
cohorts remains future work (Section~\ref{discussion}).

\section{Discussion}\label{discussion}

\paragraph{Position relative to prior work}
The pattern of which tasks carry strong signal is consistent with the canonical benchmark of Pasolli et al.~\cite{pasolli}: obesity is the least predictable task for both the abundance-table baseline and our pipeline (ROC-AUC $0.639$ and $0.592$), so weak performance there reflects a known signal floor of the task rather than a failure of our representation.

\paragraph{Where the signal lives}
The component ablation (Table~\ref{tab:ablation}) points to the prefix as the main carrier of the downstream signal: the two prefix-based representations lead, the LoRA factors alone are weakest, and their raw concatenation does not improve on the prefix. That the two \emph{smallest} representations (dimension $73{,}728$) are also the strongest is consistent with the extreme dimensionality-to-sample-size regime of these cohorts, where a parsimonious representation generalizes more reliably than a larger one. Prefix delta self-attention captures this signal at the same dimension as the prefix while folding in the LoRA updates through attention.
\paragraph{Cost, value, and bounds}
The embedding is computationally expensive: each metagenome requires its own GPU-based PEFT pass, on average about $1.9$ A100 GPU-hours per epoch (about $5.7$ for the three-epoch fit used here), whereas the abundance-table baseline trains in minutes on CPU. In return it requires no reference-based taxonomic profiling and, by construction, retains reads that abundance profiling discards (e.g., from organisms absent from the reference database), though whether this recovers predictive signal remains an untested hypothesis. Since the method does not outperform the abundance-table baselines overall (Section~\ref{results-benchmark}), we read it as a first proof of concept rather than a competitive result: a reference-free, weights-as-embedding pipeline is worth developing even before it matches abundance tables, particularly where reference databases are incomplete. The cross-stage transfer results (Table~\ref{tab:transfer}) point in the same direction, promising yet constrained: the prefix signal partially generalizes across acquisition stages within a cohort, but transfer across independent studies remains future work.

\begin{table*}[t]
  \centering
  \footnotesize
  \caption{Distribution-level contamination control: embedding-time MLM evaluation
  loss for metagenomes whose early reads entered continuous pretraining
  (Pretrain, $75\%$) versus metagenomes held out entirely (Control, $25\%$).
  $\Delta_{\mathrm{mean}}=$ Pretrain $-$ Control; a negative value is the
  leakage-suspicious direction. Two-sided Welch's $t$-test.}
  \label{tab:contamination}
  \begin{tabular}{l c c c c c}
    \toprule
    Cohort & Pretrain ($75\%$) & Control ($25\%$) & $\Delta_{\mathrm{mean}}$ & Cohen's $d$ & $p$ \\
    \midrule
    Cirrhosis  & $4.79 \pm 0.11$ ($n{=}172$) & $4.78 \pm 0.10$ ($n{=}59$) & $+0.004$ & $+0.03$ & $0.82$ \\
    IBD        & $4.71 \pm 0.12$ ($n{=}81$) & $4.77 \pm 0.11$ ($n{=}29$) & $-0.056$ & $-0.47$ & $0.024$ \\
    Obesity    & $4.72 \pm 0.09$ ($n{=}189$) & $4.70 \pm 0.11$ ($n{=}64$) & $+0.018$ & $+0.18$ & $0.23$ \\
    T2D       & $4.70 \pm 0.15$ ($n{=}257$) & $4.70 \pm 0.13$ ($n{=}87$) & $-0.005$ & $-0.03$ & $0.79$ \\
    \bottomrule
  \end{tabular}
\end{table*}

\paragraph{Contamination control}
Beyond the read-level disjointness of Section~\ref{method-pretrain}, the held-out $25\%$ group lets us probe distribution-level leakage: we compare embedding-time MLM loss between metagenomes seen (in their early reads) during continuous pretraining and those held out entirely (Table~\ref{tab:contamination}); a systematically lower loss on the pretrained group would indicate leaked cohort-level information.
The other cohorts show negligible differences ($|d|<0.2$, $p>0.2$); IBD shows a borderline effect ($d=-0.47$, $p=0.024$) in the leakage-suspicious direction. As the only one of four cohorts to reach $p<0.05$, and given IBD's very small held-out control ($n=29$), we read it as noise rather than systematic leakage and flag it for follow-up.
This control compares MLM loss, a self-supervised proxy; it bounds but does not fully exclude effects on downstream classification.

\section{Conclusion}\label{conclusion}

We introduced what is, to our knowledge, the first end-to-end pipeline for
microbiome-based clinical prediction that operates directly on raw metagenomes.
Each metagenome is cast as a self-supervised masked language modeling task, and the
resulting PEFT weights serve as a fixed-size, reference-free embedding, bypassing the
heuristic abundance-table reconstruction from DNA reference databases that has defined
the field so far. A component ablation localizes the usable downstream signal in the
prefix, and a within-cohort cross-stage transfer test gives preliminary evidence that
this signal partially generalizes across acquisition stages.

Across four Pasolli cohorts, the method is a proof of concept rather than a competitive
result: the abundance-table random forest attains the higher mean ROC-AUC on three of
the four tasks, and where our pipeline is competitive the remaining gaps fall within
run-to-run variation. We nonetheless argue the direction is worth developing before it
matches abundance tables, since it requires no reference-based profiling and, by
construction, retains reads that reference databases discard, an advantage that grows as
those databases remain incomplete. We list below the principal limitations of the current
implementation, each paired with the future-work lever most likely to narrow the
remaining gap:
\begin{itemize}
  \item \emph{Computational cost.} Each per-metagenome embedding requires its own
  multi-GPU PEFT pass on top of an already expensive continuous pretraining run, which
  limits the practicality of scaling the approach to substantially larger cohorts without
  a more efficient embedding procedure.
  \item \emph{Alternative PEFT designs.} We chose prefix tuning together with LoRA for
  interpretability and expressivity reasons (Section~\ref{method-readouts}). Adapter
  modules~\cite{adapter} or IA3~\cite{ia3}, either as the embedding parameter set or as
  part of the continuous pretraining-time architecture, are natural alternatives.
  \item \emph{Embedding combination function.} Beyond the four representations compared
  here (prefix, LoRA, their concatenation, and prefix delta self-attention), learned or
  layer-structure-preserving pooling of the PEFT state remains to be explored.
  \item \emph{Longer continuous pretraining.} The continuous pretraining loss had not
  plateaued at the end of our three resumed runs (Fig.~\ref{fig:training_loss}).
  Additional computation on the same corpus is the most direct candidate improvement.
  \item \emph{Generalization and richer features.} A full cross-study transfer across
  independent cohorts, strain- and gene-level features beyond species signal, larger
  genomic foundation models such as METAGENE-1~\cite{metagene1}, and explicit
  batch-effect correction are natural next steps toward a method that could match or
  exceed abundance-table baselines.
\end{itemize}

Beyond microbiome data, the construction is not specific to metagenomes: it applies to any
data point that decomposes into a set of inner instances (Section~\ref{method-peftembed}),
pointing to fixed-size, reference-free embeddings of large unordered or loosely structured
collections as a broader avenue.



\bibliographystyle{IEEEtran}
\bibliography{article}

\end{document}